\documentclass[sigconf]{acmart}

\AtBeginDocument{%
  }

\setcopyright{acmlicensed}
\copyrightyear{2027}
\acmYear{2027}
\setcopyright{cc}
\setcctype{by}
\acmConference[KDD '27]{Proceedings of the 33rd ACM SIGKDD Conference on Knowledge Discovery and Data Mining V.1}{August 01--05, 2027}{San Jose, CA, USA}
\acmBooktitle{Proceedings of the 33rd ACM SIGKDD Conference on Knowledge Discovery and Data Mining V.1 (KDD '27), August 01--05, 2027, San Jose, CA, USA}
\acmDOI{10.1145/3862868.3871188}
\acmISBN{979-8-4007-3134-1/2027/08}

\usepackage{amsmath}
\usepackage{graphicx}
\usepackage{subcaption}
\usepackage[ruled,linesnumbered]{algorithm2e}
\usepackage{stfloats}
\usepackage[normalem]{ulem}

\usepackage{amsthm}
\newtheorem{proposition}{Proposition}

\begin{document}

\title{FHT: Federated Hoeffding Trees for Distributed Stream Mining}

\author{George Savva}
\affiliation{%
  \institution{Cyprus University of Technology}
  \city{Limassol}
  \country{Cyprus}
}
\email{gec.savva@edu.cut.ac.cy}
\orcid{0009-0002-0923-1270}

\author{Mohammed S. Elbamby}
\affiliation{%
  \institution{Telefónica Research}
  \city{Barcelona}
  \country{Spain}
}
\email{mohammed.elbamby@telefonica.com}
\orcid{0000-0003-0078-3933}

\author{Herodotos Herodotou}
\affiliation{%
  \institution{Cyprus University of Technology}
  \city{Limassol}
  \country{Cyprus}}
\email{herodotos.herodotou@cut.ac.cy}
\orcid{0000-0002-8717-1691}


\begin{abstract}
Learning from distributed, high-velocity data streams is increasingly constrained by privacy regulations and performance considerations that preclude centralized processing. To address these challenges, we propose the Federated Hoeffding Tree (FHT), a novel framework for structural model aggregation in distributed streaming environments. We investigate the trade-offs between two network topologies, a global aggregation star and a decentralized bidirectional P2P ring. Extensive evaluations across five different benchmarks demonstrate that our federated learning approach consistently recovers performance lost to data fragmentation, approaching the theoretical centralized upper bound. We further show that FHT effectively handles label-skew, non-IID data by aggregating the leaf statistics of the local trees into one shared tree, whose Macro F1 remains stable from IID to extreme label skew. FHT also outperforms batch-based federated tree baselines, improving Macro F1 by up to 38\% over FedTree and 54\% over Federated Random Forest. It also achieves a higher Macro F1 than two federated streaming baselines across all configurations, by up to 28\% over Fed-VFDT and 19\% over a voting ensemble. Finally, we confirm that the decentralized P2P topology achieves the same predictive accuracy as the global star model, offering a robust alternative that eliminates single points of failure while maintaining scalability.
\end{abstract}




\maketitle

\section{Introduction}

The exponential growth in data generated by Internet of Things (IoT) devices, mobile devices, and digital transactions has changed how machine learning (ML) is used \cite{mohammadi2018iot}. In many real-world applications, such as network intrusion detection, financial fraud monitoring, sensor network analysis, and more, data is not static but arrives as a continuous, high-speed stream \cite{gama2008knowledge}. Traditional batch learning algorithms, which require access to the entire dataset at once, cannot handle these environments due to memory constraints and the need for real-time adaptability \cite{bdcc10010028}. As a result, \textit{streaming ML algorithms} have become increasingly common. These methods, such as the Hoeffding Tree \cite{10.1145/347090.347107}, Adaptive Random Forest \cite{gomes2017adaptive}, and Tree-Augmented Naive Bayes \cite{10.1007/3-540-36131-6_4}, process instances sequentially and exactly once to update the model in real-time \cite{10.1145/502512.502529}.

While stream mining algorithms address real-time processing and learning, they fall short in addressing the challenges of data distribution and privacy compliance. In many scenarios, data is distributed across multiple edge nodes that are prohibited from sharing raw data due to privacy regulations, such as GDPR. \textit{Federated Learning} (FL) offers a practical solution to this challenge. With FL, clients train models locally with their private data and exchange only model updates with a central server for aggregation or within a decentralized topology, allowing them to build a global model without sharing raw data instances \cite{pmlr-v54-mcmahan17a}.

A critical component of FL is the \textit{aggregation or merge algorithm}, which aggregates local model updates into an enhanced global state. While parameter averaging works well for neural networks (e.g., FedAvg \cite{pmlr-v54-mcmahan17a}), it is not directly applicable to decision trees, as local models develop divergent structures based on their private data distributions.
While custom merge algorithms have been proposed for decision trees and forests (e.g., \cite{10.1145/3412815.3416886, li2023fedtree, lu2022distillation}), 
they rely on static batch-based merging and are not applicable in streaming environments, where models evolve continuously. A recent streaming approach, Fed-VFDT \cite{11272544}, synchronizes clients' split decisions but does not combine their statistics.
To address this gap, we propose a federated merge algorithm for the Hoeffding Tree (HT), the most widely used streaming classifier \cite{gomes2019machine}. 
The \textit{Federated Hoeffding Tree~(FHT)} contains a mechanism to merge multiple distributed HTs into a unified global model that learns from multiple IID or non-IID data streams and maintains predictive performance without accessing raw instances. We also investigate the trade-offs between traditional global aggregation and peer-to-peer (P2P) topologies in terms of learning efficiency and robustness. 
Our main contributions are:

\begin{itemize}
    \item \textbf{Federated Hoeffding Tree:} A novel aggregation algorithm for streaming decision trees that maintains the structural integrity and efficiency of standard Hoeffding Trees (HT).
    \item \textbf{Topological Flexibility:} A comparison of global aggregation star and decentralized P2P ring topologies, showing that P2P maintains performance parity with global while eliminating the need for a centralized coordinator.
    \item \textbf{Robustness to Non-IID Data:} A robustness analysis using Dirichlet partitioning ($\alpha$) reveals our method remains stable across the full spectrum of statistical heterogeneity, from uniform (IID) to extreme non-IID distributions.
    \item \textbf{Empirical Evaluation:} Extensive evaluation on five benchmarks, including streams with extreme class imbalance, demonstrates that our federated approach outperforms independent local models under IID partitioning, as well as batch-based and streaming federated tree baselines.
\end{itemize}

The remainder of the paper is organized as follows.
Section \ref{sec:backround} discusses background and related work.
Section \ref{sec:proposed_fht_alg} presents the proposed FHT algorithm, and
Section \ref{sec:federated-topologies} presents the network topologies and data partitioning methodologies considered.
Section \ref{sec:results} presents the experimental evaluation, while Section \ref{sec:discussion} discusses the key insights and Section \ref{sec:conclusions} concludes the paper.
Theoretical and empirical analyses for FHT's convergence are deferred to the Appendix.

\section{Background and Related Work}
\label{sec:backround}

In this section, we explain the standard Hoeffding Tree algorithm and categorize existing federated merge algorithms into structure-, weight-, logic-, and dataset-based approaches.

\subsection{Hoeffding Tree and Streaming Learning}

Unlike traditional batch learning, where the algorithm has full access to a static, complete dataset, stream learning operates under strict resource and temporal constraints. A data stream is an unbounded sequence of instances arriving continuously. The learner must process each instance once, known as the one-pass constraint, update its internal state, and be ready to predict the next instance immediately \cite{bifet2018machine}. 
The Hoeffding Tree (HT) \cite{10.1145/347090.347107} is the standard classification algorithm for streaming environments. It constructs a decision tree incrementally by replacing leaf nodes with split nodes once sufficient statistical information is acquired. Instead of storing raw instances, the Hoeffding Tree maintains sufficient statistics at each leaf, comprising count matrices (for categorical attributes) and distribution summaries (for numerical attributes) that record the frequency of each class label for each attribute. These statistics are used to calculate attribute-split merit metrics, such as Information Gain, without retaining past data. Moreover, the HT uses the Hoeffding Bound to quantify the confidence of a split. The Hoeffding Bound provides a statistical guarantee that with some probability, the difference between the true and estimated sample means is bounded. This allows the tree to decide when there is enough data to split a node, enabling the tree to grow asymptotically close to a batch-trained tree while processing the stream continuously.

\subsection{Federated Learning and Merge Algorithms}

Federated Learning (FL) is a joint training setup where multiple nodes (clients) learn a shared model while keeping their local data streams private \cite{pmlr-v54-mcmahan17a}. Instead of moving instances to a central repository, each client maintains its own stream, updates a local model, and periodically sends their model back to a coordinator or to neighboring peers for aggregation. 
The \textit{merge algorithm} combines local updates into a refined global model that reflects the collective knowledge of all clients. This merging process determines how well FL can handle heterogeneous data.
In the context of tree-based models, such as Hoeffding Trees, merging is particularly challenging compared to neural networks. While neural networks often share a fixed architecture allowing for parameter averaging (e.g., FedAvg \cite{pmlr-v54-mcmahan17a}, FedProx \cite{li2020federated}, SCAFFOLD \cite{pmlr-v119-karimireddy20a}), decision trees grown on different data sets typically develop divergent structures \cite{blockchains2010003}. 

Existing tree-merging algorithms generally follow 4 approaches. \textbf{Structure-based} methods focus on aligning hierarchical topologies. Federated Forest \cite{liu2020federated} maintains a shared unified structure across vertical FL clients, computing predictions via leaf-node intersections. Fan and Li \cite{10.1145/3412815.3416886} achieve lossless compression by stacking hypercube partitions from multiple trees into a single, mathematically equivalent super tree. \textbf{Weight-based} methods treat the tree partition as a set and aggregate sample weights or statistical summaries within each partition. FedTree \cite{li2023fedtree} and SimFL \cite{Li_Wen_He_2020} merge learning progress by aggregating gradient histograms or Locality-Sensitive Hashing-based gradients, respectively, for Gradient Boosting Decision Trees. Kargupta et al. \cite{kargupta2004fourier} merge trees in the spectral domain using weighted sums of Fourier coefficients. \textbf{Logic-based} methods treat trees as logical rules. Works by Andrzejak et al. \cite{6597210} and Interpretable Client Decision Tree Aggregation (ICDTA) \cite{ARGENTEGARRIDO2025121711} decompose trees into decision paths. Merging is achieved by computing the Cartesian product or intersection of these rules and resolving label conflicts via probability averaging. \textbf{Dataset-based} methods use knowledge distillation to fit a student tree to the outputs of teacher models. For instance, the Knowledge Distillation Decision Tree (KDDT) \cite{lu2022distillation} generates pseudo-data to distill ensemble knowledge into an interpretable decision tree using hybrid induction.

However, these frameworks rely on static batch processing, making them unsuitable for stream mining, in which instances are processed in a single pass \cite{marfoq2023federated}. A recent exception is Fed-VFDT \cite{11272544}, a federated streaming Hoeffding tree that keeps a single tree structure synchronized across clients by coordinating split decisions: a client whose leaf passes the Hoeffding test sends a split proposal to the server, the server selects one proposal per round, and all clients apply it. In other words, only the split decision is coordinated, whereas the clients' leaf statistics are never combined, so each split is decided based on a single client's statistics. On the contrary, we propose a merge algorithm for Hoeffding Trees that combines the leaf statistics from all clients into a single tree and determines its splits based on the combined statistics.

\section{Federated Hoeffding Tree Algorithm}
\label{sec:proposed_fht_alg}

The proposed FHT is a streaming classification model that merges the statistics of local trees into a global model without sharing raw instances.
These statistics reside in the leaf nodes of the local trees and consist of \textit{class counts}, which record how often each target label (class) has been observed, and \textit{attribute observers}, which record the distribution of input feature values for each attribute. These statistics are used to calculate prediction probabilities and estimate distribution variance for split decisions. When a leaf is replaced by a split node, FHT keeps the leaf's attribute observers at the split node, where they are no longer updated and are used only during merging. The FHT performs a statistical reconstruction of the class counts and attribute observers, ensuring that the merged model reflects the cumulative learning of the combined data streams. 

\begin{figure*}[t]
    \centering
    \includegraphics[width=\linewidth]{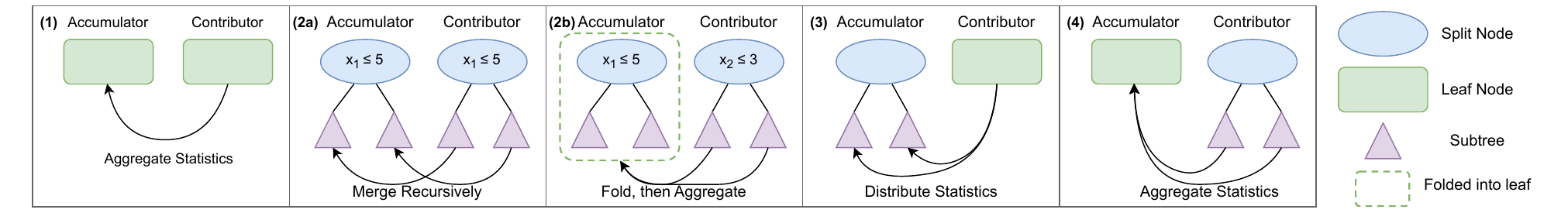} 
    \caption{Visual representation of the four structural merge cases during the recursive aggregation of FHTs.}
    \Description{Visual representation of the four structural merge cases during the recursive aggregation of FHTs.}
    \label{fig:cases}
\end{figure*}

In a streaming federated setup, maintaining a separation between historical and new data is critical to ensure the global model grows incrementally as new data arrives. Hence, our algorithm maintains two parallel sets of statistics for every leaf node: the \textit{total statistics}, which accumulate the class counts and attribute observers for all instances processed by the node, and the \textit{block statistics}, which accumulate the new data since the last merge operation.

\subsection{Federated Node Merge}

Algorithm \ref{alg:node_merge} shows the proposed \textbf{Federated Node Merge} algorithm.
To update the global model, the algorithm combines the knowledge from a local client model (the \textit{Contributor}) into the global model (the \textit{Accumulator}). As illustrated in Figure \ref{fig:cases}, this process is not a simple summation of parameters but a structural traversal that begins at the root of both trees. The algorithm recursively navigates down the branches, comparing the corresponding nodes at each level. Because Hoeffding Trees grow asynchronously based on local data distributions, the structures of the two trees may differ. To handle this, our algorithm identifies the specific structural relationship between the current pair of nodes and applies one of four distinct merge strategies depending on whether the merged nodes are matching (leaf/split) or mismatching, with a sub-case for split nodes whose tests differ.
Depending on the case, we use Algorithm \ref{alg:distribute_stats} to scale and distribute statistics before merging or Algorithm \ref{alg:attribute_merge} to merge the statistics directly.

\vspace{2pt}\noindent\textbf{Case 1: Leaf-to-Leaf Aggregation.}
In the scenario where both nodes are leaves (Alg. \ref{alg:node_merge}, lines 1-17), the merge is performed by directly aggregating their statistics. The observed class distribution is updated by summing the contributor's block counts into the accumulator's total and block counters (lines 3-7), improving the model's estimate of class frequencies. At the same time, the node's total and block weights are incremented to reflect the combined sample size.
Next, the algorithm iterates through every attribute in the leaf. It calls Algorithm \ref{alg:attribute_merge} to merge the statistics for each feature (lines 8-13). 
If the node uses adaptive learning (an advanced feature of HTs where a Naive Bayes classifier is maintained at some leaves) (lines 14-17), the prediction accuracy metrics are aggregated to maintain the historical data needed to dynamically switch between the Majority Class and Naive Bayes classifiers.
Adding to the \textit{total} statistics ensures the global model's predictions reflect the latest data from all peers, while adding to the \textit{block} statistics allows the accumulator to track the volume of new data arriving across the federation, which will be used at the end of the merge process to check whether a split is beneficial for each leaf.

\begin{algorithm}[ht!]
\caption{Federated Node Merge}
\label{alg:node_merge}
\small

\KwIn{$N_{acc}$ \hfill // Accumulator Node (absorbs stats)}
\KwIn{$N_{con}$ \hfill // Contributor Node (provides stats)}
\KwOut{Updated $N_{acc}$ with aggregated statistics}

// \textit{Case 1: Structural Match (Leaf + Leaf)} \\
\uIf{$N_{acc}$ is Leaf \textbf{and} $N_{con}$ is Leaf}{
    
    // Aggregation of Class Distribution \\
    $N_{acc}.TotalClassCounts \mathrel{+}= N_{con}.BlockClassCounts$ \\
    $N_{acc}.BlockClassCounts \mathrel{+}= N_{con}.BlockClassCounts$ \\
    $N_{acc}.TotalWeight \mathrel{+}= N_{con}.BlockWeight$ \\
    $N_{acc}.BlockWeight \mathrel{+}= N_{con}.BlockWeight$ \\

    // Aggregation of Attribute Observers \\
    \For{each attribute $Att_i$}{
        $Obs_{acc} = N_{acc}.getObserver(Att_i)$ \\
        $Obs_{con} = N_{con}.getObserver(Att_i)$ \\
        MergeAttributeObservers$(Obs_{acc}, Obs_{con})$ \hfill // Alg. \ref{alg:attribute_merge} \\
    }

    //Aggregation of Prediction Performance \\
    \If{$N_{acc}$ uses Naive Bayes}{
        $N_{acc}.NB\_TotalMetrics \mathrel{+}= N_{con}.NB\_BlockMetrics$ \\
    }
}

// \textit{Case 2a: Structural Match (Split + Split; same split test)} \\
\uElseIf{$N_{acc}$ is Split \textbf{and} $N_{con}$ is Split \textbf{and} SameSplitTest$(N_{acc}, N_{con})$}{
    \For{each child index $k$ in $N_{con}$}{
        $Child_{acc} = N_{acc}.getChild(k)$ \\
        $Child_{con} = N_{con}.getChild(k)$ \\
        FederatedNodeMerge$(Child_{acc}, Child_{con})$ \hfill // Alg. \ref{alg:node_merge} \\
    }
}

// \textit{Case 2b: Structural Match (Split + Split; different split tests)} \\
\uElseIf{$N_{acc}$ is Split \textbf{and} $N_{con}$ is Split}{
    $N_{acc} =$ FoldToLeaf$(N_{acc})$ \\
    FederatedNodeMerge$(N_{acc}, N_{con})$ \hfill // Alg. \ref{alg:node_merge} \\
}

// \textit{Case 3: Structural Mismatch (Accumulator is deeper)} \\
\uElseIf{$N_{acc}$ is Split \textbf{and} $N_{con}$ is Leaf}{
    DistributeLeafToChildren($N_{acc}$, $N_{con}$) \hfill // Alg. \ref{alg:distribute_stats} \\
}

// \textit{Case 4: Structural Mismatch (Contributor is deeper)} \\
\uElseIf{$N_{acc}$ is Leaf \textbf{and} $N_{con}$ is Split}{
    $N_{temp\_leaf} =$ AggregateLeafStats$(N_{con})$ \\
    FederatedNodeMerge($N_{acc}$, $N_{temp\_leaf}$) \hfill // Alg. \ref{alg:node_merge} \\
}
\end{algorithm}

\begin{algorithm}[ht!]
\caption{Distribute Leaf Statistics to Split Children}
\label{alg:distribute_stats}
\small

\KwIn{$N_{split}$, $N_{leaf}$ \hfill // Accumulator (Split) and Contributor (Leaf)}
\KwOut{Statistics from $N_{leaf}$ distributed into children of $N_{split}$}

$Classes = N_{leaf}.getClasses()$ \\
$TotalObserved = 0$ \hfill // Initialize vector of zeros; size of Classes\\
// Calculate total weight per class across all existing branches \\
\For{each child $Child_k$ in $N_{split}$}{
    $TotalObserved \mathrel{+}= Child_k.ClassCounts$ \\
}

\For{each child $Child_k$ in $N_{split}$}{
    // Create a temporary leaf copy to modify \\
    $N_{temp} = Copy(N_{leaf})$ \\
    
    \For{each class $c \in Classes$}{
        
        // Calculate proportion $p$ for this branch \\
        \uIf{$TotalObserved[c] > 0$}{
            $p = W_{child_k}(c) / TotalObserved[c]$ \\
        }
        \uElseIf{$\sum_j W_{child_j} > 0$}{
            $p = W_{child_k} / \sum_j W_{child_j}$ \\
        }
        \Else{
            $p = 1/K$ \\
        }
       
    ScaleStatistics($N_{temp}, c, p$)\\
    }
    
    // Recursively merge the scaled leaf into the specific child \\
    FederatedNodeMerge$(Child_k, N_{temp})$ \hfill // Alg. \ref{alg:node_merge} \\
}

\end{algorithm}

\vspace{2pt}\noindent\textbf{Case 2: Split-to-Split Aggregation.}
When both nodes are Split nodes that split on the same attribute with the same threshold (numeric) or the same branch mapping (nominal) (Alg. \ref{alg:node_merge}, lines 18-24), the merge process follows the existing tree structure. The algorithm iterates over the child branches of the Contributor node and recursively calls the merge function on the corresponding child nodes of the Accumulator. This recursive traversal continues down the tree until leaves are reached or a structural mismatch is encountered.
When the two Split nodes differ in the attribute or in the split value (Case 2b, lines 25-28), their children do not describe the same regions and cannot be paired. The Accumulator's split subtree is then folded into a single leaf that keeps both its total and its block statistics (line 27). The observers stored at a split node hold the statistics gathered before the split, and the leaf observers hold the statistics gathered after it, so adding them rebuilds the full history of the region without counting anything twice. The Contributor's Split node is then merged into this new leaf using Case 4 (line 28), and the leaf is re-evaluated for splitting on the combined statistics at the end of the merge process.

\vspace{2pt}\noindent\textbf{Case 3: Accumulator is Deeper (Split + Leaf).}
A mismatch occurs when the Accumulator is a Split node, but the Contributor is a Leaf (Alg. \ref{alg:node_merge}, lines 29-31). In this case, the Contributor's data must be distributed across the Accumulator's branches. To handle this, we use Algorithm \ref{alg:distribute_stats}, which computes the distribution of the contributor leaf's data across the existing branches of the split node. First, it calculates the total weight for each class across all existing children of the Accumulator (Lines 2-6), which serves as the basis for the proportional allocation of the Contributor's statistics. The algorithm then iterates through each child branch, creating a temporary copy of the Contributor leaf to avoid destructive modification (line 9). 
For each class $c$, a distribution proportion $p$ is calculated (lines 10-18). If class $c$ has been observed below the split, $p$ is the ratio of the child's weight for class $c$, $W_{child_k}(c)$, to the total observed weight of that class (lines 12-13). If class $c$ has not been observed below the split, $p$ is the child's share of all instances, where $W_{child_k}$ is the total weight of child $k$ over all classes (lines 14-15). If no instances have been observed below the split, the statistics are divided equally among the $K$ children (lines 16-17). The statistics for class $c$, including its class count and the corresponding attribute observers, are then scaled by $p$ (line 19), slicing the leaf's data for that class to fit the specific branch, so that none of the Contributor's statistics are discarded.
Finally, this scaled leaf is recursively merged into the corresponding child node using Algorithm \ref{alg:node_merge} (line 22).

\vspace{2pt}\noindent\textbf{Case 4: Contributor is Deeper (Leaf + Split).}
When the Accumulator is a Leaf, and the Contributor is a Split (Alg. \ref{alg:node_merge}, lines 32-35), it indicates that the Contributor grew more than the Accumulator. To merge this deeper model into the Accumulator without forcing a premature split, the algorithm aggregates the statistics from the Contributor's leaves into a new temporary leaf that represents the accumulated knowledge from those leaves (line 34).
The temporary leaf is then recursively merged into the Accumulator node using Algorithm \ref{alg:node_merge} (line 35).

\begin{algorithm}[t]
\caption{Merge Attribute Observers}
\label{alg:attribute_merge}
\small

\KwIn{$Obs_{acc}$, $Obs_{con}$ \hfill // Accumulator and Contributor Observers}
\KwOut{Updated $Obs_{acc}$ with contributor statistics}

// \textit{Case 1: Numeric Attribute (Gaussian)} \\
\uIf{$Obs_{acc}$ is Gaussian \textbf{and} $Obs_{con}$ is Gaussian}{
    \For{each class $c$}{
        $Est_{acc} = Obs_{acc}.getEstimator(c)$ \\
        $Est_{con} = Obs_{con}.getEstimator(c)$ \\
        
        // Update accumulator's total metrics using Eq. (1)-(3) \\
        Update($Est_{acc}.TotalMetrics$, $Est_{con}.BlockMetrics$) \\
        
        // Update accumulator's block metrics using Eq. (1)-(3) \\
        Update($Est_{acc}.BlockMetrics$, $Est_{con}.BlockMetrics$) \\
         
        // Update accumulator's range boundaries \\
        $Obs_{acc}.Min[c] = \min(Obs_{acc}.Min[c], Obs_{con}.Min[c])$ \\
        $Obs_{acc}.Max[c]~=~\max(Obs_{acc}.Max[c], Obs_{con}.Max[c])$ \\
    }
}

// \textit{Case 2: Nominal Attribute (Discrete)} \\
\uElseIf{$Obs_{acc}$ is Nominal \textbf{and} $Obs_{con}$ is Nominal}{
    \For{each class $c$}{
        // Retrieve the contributor block statistics \\
        $Block_{con} = Obs_{con}.getBlockStats(c)$ \\
        
        \For{each attribute value $v$ in $Block_{con}$}{
            // Add weight to both Total and Block counts \\
            $Weight = Block_{con}.getWeight(v)$ \\
            $Obs_{acc}.TotalCounts[c][v] \mathrel{+}= Weight$ \\
            $Obs_{acc}.BlockCounts[c][v] \mathrel{+}= Weight$ \\
        }
    }
}
\end{algorithm}

Our proposed aggregation algorithm recursively merges a local model into the global model, starting at their respective root nodes and using Alg. \ref{alg:node_merge}. Upon completion, the global model's leaf nodes are evaluated for potential splits under standard Hoeffding Tree criteria, allowing the global structure to expand using the newly integrated knowledge. Finally, all participating nodes reset their block statistics to zero, ensuring that previously contributed data is not merged again in subsequent rounds.

\subsection{Aggregation of Statistics}

The validity of the Federated Hoeffding Tree relies on its ability to reconstruct the state of the global data stream. For nodes with matching structures, the FHT aggregates statistics using Algorithm \ref{alg:attribute_merge}, ensuring the result is mathematically equivalent to a centralized aggregation. In cases of structural mismatch, the algorithm uses a probabilistic distribution to approximate the global state, as explained in Algorithm \ref{alg:distribute_stats}, by proportionally merging statistics from a contributor node into the accumulator's child nodes.

For numeric attributes, the FHT maintains for each class value the mean ($\mu$) and the sum of squared deviations from the mean ($SSD$) to compute the variance. When merging a contributor node (with weight $n_C$, mean $\mu_C$, and sum of squares $SSD_{C}$) into an accumulator node ($n_A, \mu_A, SSD_{A}$), we use the pairwise update formulas from Chan et al. \cite{10.1007/978-3-642-51461-6_3}.
The combined weight is:
\begin{equation}
n' = n_A + n_C
\end{equation}

The new mean is the weighted average of the means:
\begin{equation}
\mu' = \frac{n_A \times \mu_A + n_C \times \mu_C}{n'}
\end{equation}

The new $SSD$ is computed using the following equation:
\begin{equation}
SSD' = SSD_A + SSD_C + \frac{n_A \times n_C}{n'} (\mu_A - \mu_C)^2
\end{equation}

As described in Algorithm \ref{alg:attribute_merge}, for numeric attributes with Gaussian estimators (lines 2-13), the algorithm distinguishes between \textit{total metrics} (global history) and \textit{block metrics} (recent window). 
The merging process updates the Accumulator's total and block metrics using the Contributor's block metrics, ensuring that both the long-term prediction model and the short-term split evaluation mechanism absorb the contributor's latest data. 
For \textit{Nominal attributes} (lines 14-25), the algorithm retrieves the frequency of the contributor's block counts and adds them to both the total and block count matrices of the Accumulator. 

Under stationary IID streams, the merged FHT asymptotically converges in structure and leaf statistics to a centralized Hoeffding Tree (formalized in Proposition~\ref{prop:iid_convergence}, Appendix~\ref{sec:theory}).
This convergence pattern holds empirically across all five benchmarks (Appendix~\ref{sec:empirical}).

\section{Network Topologies and Data Partitioning}
\label{sec:federated-topologies}

We consider two distinct network topologies for model aggregation and investigate the trade-offs between a server-based global coordinator and decentralized peer-to-peer communication.

\vspace{2pt}\noindent
\textbf{Global Aggregation Star.}
A designated global orchestrator coordinates the federated process. When the instance counter reaches a predefined interval $I$, the nodes transmit local Hoeffding Trees to the global orchestrator for structural merging (recall Section \ref{sec:proposed_fht_alg}). The resulting unified global model is then broadcast back to all nodes to replace the local models \cite{kairouz2021advances}.

\vspace{2pt}\noindent
\textbf{Decentralized Bidirectional P2P Ring.} 
To eliminate the global coordinator, nodes form a logical circular list using a Round-Trip scheduling protocol \cite{yuan2024decentralized}. 
When a merge is triggered, the model traverses this list in two phases.
In the \textit{forward phase}, the model passes sequentially through nodes $2$ to $M$, merging each peer's local model into the traveling model.
In the \textit{backward phase}, it retraces the path from node $M-1$ to $1$. Because nodes keep processing streaming data during the forward pass, this return trip incorporates their latest updates to the fully aggregated model across the chain.
This bidirectional flow ensures that every participant receives all peer contributions by the end of the cycle. We evaluate this ring as a coordinator-free topology, using the same merge as the star, without considering node churn, failures, or heterogeneous communication.

In both topologies, $M$ nodes process distinct local data streams to build their local HT models.
Nodes share only tree structures and aggregated statistics for federation, keeping raw data entirely local.
To evaluate the framework's robustness under different degrees of data heterogeneity, we implement two partitioning strategies.

\vspace{2pt}\noindent
\textbf{Uniform Partitioning (IID).}
Instances are assigned to nodes according to a uniform distribution to model an Independent and Identically Distributed (IID) environment, ensuring that each node's data stream is statistically representative of the global distribution.

\vspace{2pt}\noindent
\textbf{Dirichlet Partitioning (Non-IID).}
To simulate realistic non-IID conditions with label skew \cite{hsu2019measuring}, we sample a probability vector $\mathbf{p}_c$ from a symmetric Dirichlet distribution $\mathrm{Dir}(\alpha)$ for each class $c$. 
The vector $\mathbf{p}_c = (p_{c,1}, \dots, p_{c,M})$ determines the likelihood of assigning an instance of class $c$ to node $m$, which allows testing the full spectrum of statistical heterogeneity.
The concentration parameter $\alpha$ dictates the amount of heterogeneity.
Low $\alpha$ (e.g., 0.1) leads to high skew, where classes are concentrated on a few nodes.
High $\alpha$ (e.g., 10) leads to low skew, converging toward IID.

\section{Experimental Evaluation}
\label{sec:results}

\begin{table*}[t!]
\centering
\begin{minipage}[t]{0.66\textwidth}
\centering
\caption{Key characteristics of evaluation datasets.}
\label{tab:datasets}
\vspace{-6pt}
\resizebox{\linewidth}{!}{%
\begin{tabular}{lrrrl}
\hline
Dataset & Instances & Features & Classes & Key Characteristics \\
\hline
Airlines \cite{ikonomovska2011learning, bifet2009data} 
& 539,383 & 7 & 2 & Flight delay prediction; Real-world concept drift \\
Forest CoverType \cite{covertype_31} 
& 581,012 & 54 & 7 & Geographic cartographic measurements \\
Gas Sensor Array \cite{gas_sensor_array_drift_at_different_concentrations_270} 
& 13,910 & 128 & 6 & Temporal drift in chemical sensor responses \\
Intrusion Detection \cite{KDDCup1999Data} 
& 494,020 & 41 & 23 & Network intrusion detection; Extreme class imbalance \\
Poker Hand \cite{poker_hand_158, 10.1145/1276958.1277329} 
& 829,201 & 10 & 10 & High-cardinality synthetic classification \\
\hline
\end{tabular}%
}
\end{minipage}
\hfill
\begin{minipage}[t]{0.32\textwidth}
\centering
\caption{HT hyperparameters.}
\label{tab:hyperparams}
\vspace{-6pt}
\scalebox{0.8}{
\begin{tabular}{ll}
\hline
Parameter & Value \\
\hline
Grace period & 100 \\
Split criterion & Information Gain \\
Split confidence ($\delta$) & 0.1 \\
Tie threshold & 0.1 \\
Leaf prediction & Naive Bayes Adaptive \\
\hline
\end{tabular}
}
\end{minipage}
\end{table*}

This section presents the evaluation of the proposed Federated Hoeffding Tree. We compare the predictive performance of the global aggregation star (Global-FHT) and decentralized bidirectional P2P ring (P2P-FHT) methods against three other baselines and three methods from related work across varying node counts and merge intervals. To simulate realistic data heterogeneity, we also compare the IID distribution against a Dirichlet distribution to generate non-IID streams across the nodes.

\subsection{Experimental Setup}
\label{sec:experimental-setup}

All experiments were conducted on an Intel Xeon Platinum 8558 server with 128 GiB RAM, using a Java implementation within the MOA framework \cite{pmlr-v11-bifet10a} with Hoeffding Trees as base learners. The source code is publicly available \cite{Savva_Herodotou}. FHT and the three baselines use the hyperparameters of Table~\ref{tab:hyperparams}, while the three methods from related work use their default settings.

\vspace{2pt}\noindent
\textbf{Datasets.}
We utilize five publicly available benchmarks that are
widely used for classification and data stream experiments: 1) \textit{Airlines}, 2) \textit{Forest CoverType}, 3) \textit{Gas Sensor Array}, 4) \textit{Intrusion Detection}, and 5) \textit{Poker Hand}. Table~\ref{tab:datasets} summarizes their main characteristics. Each dataset is processed in a single pass, in the order given by the source files, to emulate a streaming scenario.

\vspace{2pt}\noindent
\textbf{Baseline Methods.}
To benchmark the proposed federated framework, we compare it against two non-federated baselines and one federated baseline using the same Hoeffding Tree (HT) architecture, and against three federated tree methods from related work, one streaming and two batch-based:
(1) \textbf{Centralized (Central-HT):} A single model trained on the global stream. With access to all instances and no communication constraints, this represents the theoretical upper bound on predictive performance.
(2) \textbf{Independent (Independent-HT):} Data is distributed across $M$ nodes, but each HT trains in isolation without model merging or parameter exchange. 
This reflects performance when collaboration between nodes is prohibited.
(3) \textbf{Voting (Voting-HT):} Nodes follow the communication schedule of Global-FHT but perform no merging. In every $I$ instances, each node sends a copy of its local HT and receives copies from the other $M-1$ nodes. A node predicts by soft voting over its own tree and the received copies, where each tree votes with its class distribution normalized so that the sum equals 1. Nodes train only their own tree, and the received copies are frozen until the next exchange.
(4) \textbf{Fed-VFDT} \cite{11272544}: A federated streaming Hoeffding tree in which a server selects one split per round among those proposed by the clients, and the clients' leaf statistics are not combined. We use the authors' public implementation with its default settings under IID partitioning.
(5) \textbf{Federated Random Forest (FRF)} \cite{lim2024collaborative, frf_github_repo} and
(6) \textbf{FedTree} \cite{li2023fedtree}: Two batch-based federated tree methods, which train on static data and cannot update their model as the stream arrives.

All configurations of FHT, Independent-HT, and Voting-HT are repeated with six random seeds (42-47), which change how the stream is partitioned among the nodes, and we report the mean and standard deviation over the seeds.
Central-HT does not depend on the seed, and the methods from related work are single runs.

\vspace{2pt}\noindent
\textbf{Evaluation Metrics.}
We employ \textit{prequential evaluation} (test-then-train) \cite{gama2013evaluating}, where each instance validates the current model before being used for training. To assess performance under class imbalance, we report:
(1) \textbf{Accuracy:} The overall proportion of correctly classified instances;
(2) \textbf{Micro F1 score:} Aggregates totals across classes to measure instance-level performance, which makes it sensitive to majority class dominance; and
(3) \textbf{Macro F1 score:} Computes the unweighted average of per-class F1 scores to evaluate performance on minority classes.
While Micro F1 provides an instance-level view, Macro F1 score ensures class-level fairness, providing a comprehensive assessment of our framework's robustness against the label skew and imbalance inherent in the benchmarks.

We report two evaluation protocols: (1) Under \textit{per-node prequential evaluation}, each instance is scored once, by the current model of the node that receives it, before that node trains on it. The per-class counts for all nodes are summed into a single confusion matrix, and Macro F1 is averaged across all classes. Under label skew, each node's model is scored on its own skewed stream, so this protocol measures how well the models adapt to their local streams rather than how well the shared model generalizes, whereas Central-HT is scored on the whole stream. (2) Under \textit{global prequential evaluation}, all methods are scored on the same stream; each instance is first scored by one frozen global model and only then handed to its node for training; the frozen model is replaced when a merge round completes. For FHT, the frozen model is the merged tree from the last round; for Voting-HT, the soft votes of the trees exchanged at the last round are used; for Independent-HT, each local tree is frozen at the last round, and the metrics are averaged over the $M$ trees. Since Central-HT is updated after every instance, we also report \textit{Central-HT-I}, whose evaluation model is a snapshot refreshed every $I$ instances, matching the interval of the federated models.


\subsection{Impact of Node Count}
\label{subsec:nodeImpact}

The experiments compare the two federated topologies using FHT against all baseline methods across varying node counts ($M \in \{ 5, 10, 20\}$) under IID partitioning and per-node evaluation.

\begin{figure*}[t!]
    \centering
    \includegraphics[width=\linewidth]{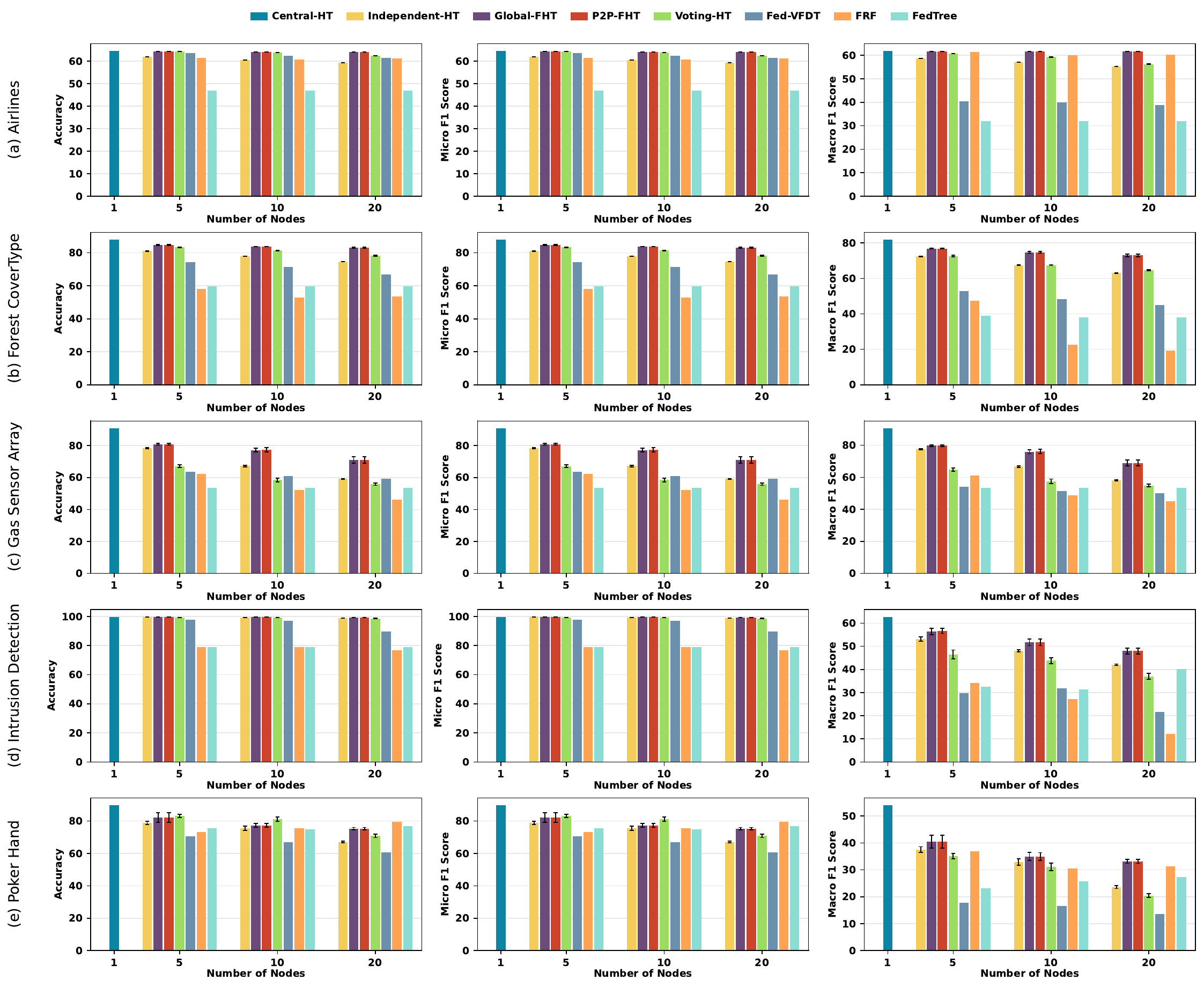} 
    \caption{Classification performance in terms of Accuracy, Micro F1, and Macro F1 across all five datasets: (a) Airlines (539k instances), (b) Forest CoverType (581k instances), (c) Gas Sensor Array (14k instances), (d) Intrusion Detection (494k instances), and (e) Poker Hand (829k instances). Bars show the mean across six seeds, and error bars show the standard deviation for Global-FHT, P2P-FHT, Independent-HT, and Voting-HT; Central-HT and the methods from related work are single runs.}
    \Description{Classification performance in terms of Accuracy, Micro F1, and Macro F1 across all five datasets: (a) Airlines (539k instances), (b) Forest CoverType (581k instances), (c) Gas Sensor Array (13k instances), (d) Intrusion Detection (494k instances), and (e) Poker Hand (829k instances). Bars show the mean across six seeds, and error bars show the standard deviation for Global-FHT, P2P-FHT, Independent-HT, and Voting-HT; Central-HT and the methods from related work are single runs.}
    \label{fig:5datasets}
\end{figure*}

\vspace{2pt}\noindent
\textbf{Airlines.}
As shown in Fig. \ref{fig:5datasets}a, our federated approaches effectively bridge the performance gap caused by data fragmentation. 
While the Central-HT sets the upper bound (Acc: 64.56\%, Macro F1: 61.84\%), the Independent-HT baseline suffers as $M$ increases, with accuracy dropping from 61.88\% ($M=5$) to 59.27\% ($M=20$).
In contrast, our Global-FHT and P2P-FHT methods exhibit remarkable stability. Even at $M=20$, both topologies maintain $\sim$64.2\% accuracy and $\sim$61.6\% Macro F1, nearly matching the centralized performance. This demonstrates that both FL approaches successfully recover the global patterns lost during stream partitioning and consistently outperform independent learning across all configurations.

\vspace{2pt}\noindent
\textbf{Forest CoverType.}
The 7-class Forest CoverType task highlights the severity of the fragmentation penalty from multiple nodes, illustrated in Fig. \ref{fig:5datasets}b. 
Central-HT establishes the upper bound (Acc: 88.03\%, Macro F1: 81.94\%), while Independent-HT performance collapses as $M$ increases, dropping to 74.73\% accuracy and 63.01\% Macro F1 at $M=20$.
This decline confirms that isolated nodes cannot capture the complex relationships among features in the global distribution. 
Our federated approaches effectively recover this lost performance.
At $M=5$, both Global and P2P-FHT significantly outperform independent nodes (84.77\% vs. 81.10\% Acc). Even at $M=20$, the federated models maintain 83.13\% accuracy and 73.11\% Macro F1, exceeding the performance of a 5-node independent setup despite having 4$\times$ less data per node.

\vspace{2pt}\noindent
\textbf{Gas Sensor Array.}
The Gas Sensor dataset (Fig. \ref{fig:5datasets}c) reveals the impact of data sparsity. Central-HT achieves high performance (Macro F1: 90.69\%), but a gap emerges in the distributed settings at $M=5$, of $\sim$10\% for the federated models and $\sim$13\% for Independent-HT.
We attribute this divergence to the high-dimensional feature space (128 features) relative to the small sample size (13,910). In a distributed environment, partitioning further reduces data density, making it statistically difficult for local nodes to satisfy the Hoeffding bound required for confident splitting. While Central-HT has sufficient density to support frequent tree growth, federated models struggle with smaller partitions. Despite this, federated approaches remain resilient; at $M=20$, they achieve a 69.00\% Macro F1, significantly outperforming Independent-HT (58.22\%).

\vspace{2pt}\noindent
\textbf{Intrusion Detection.}
The Intrusion Detection benchmark (Fig. \ref{fig:5datasets}d) presents extreme class imbalance, with majority classes (e.g., smurf) outnumbering rare attacks (e.g., spy) by five orders of magnitude (280k vs. 2). 
While Central-HT achieves 99.80\% accuracy, its 62.77\% Macro F1 score highlights the inherent difficulty of classifying rare instances even with global data access.
In the Independent-HT baseline, the probability of any single node observing sufficient rare-class examples to trigger a tree split decreases as $M$ increases. 
This causes the Macro F1 to collapse from 53.11\% ($M=5$) to 42.07\% ($M=20$), despite maintaining high accuracy (>98.9\%).
Our FL methods provide a crucial advantage by aggregating sparse evidence from rare classes across nodes. 
At $M=5$, both Global and P2P-FHT improve Macro F1 to $\sim$56.5\% (vs. 53.11\%). Even at $M=20$, federation maintains a 5.9\% Macro F1 lead over independent models, demonstrating that structural aggregation is vital for learning minority class patterns in fragmented, imbalanced streams.

\vspace{2pt}\noindent
\textbf{Poker Hand.}
As shown in Fig. \ref{fig:5datasets}e, Central-HT sets the upper bound (Acc: 89.67\%, Macro F1: 53.94\%), while both Global and P2P-FHT reach 82.14\% accuracy and 40.45\% Macro F1 at $M=5$. \mbox{Independent-HT} performance collapses under partitioning, with accuracy dropping from 78.93\% ($M=5$) to 67.07\% ($M=20$), and Macro F1 falling to 23.59\%.
Our federated approaches mitigate this decline; even at $M=20$, they maintain 75.30\% accuracy and a Macro F1 of 33.13\%, matching independent models trained on twice as much data per node ($M=10$, 32.86\%). These results confirm that our merging preserves complex classification patterns better than isolated learning does, even in high-entropy synthetic distributions.

\begin{figure*}[t]
    \centering
    \begin{subfigure}{0.19\textwidth}
        \centering
        \includegraphics[width=\linewidth]{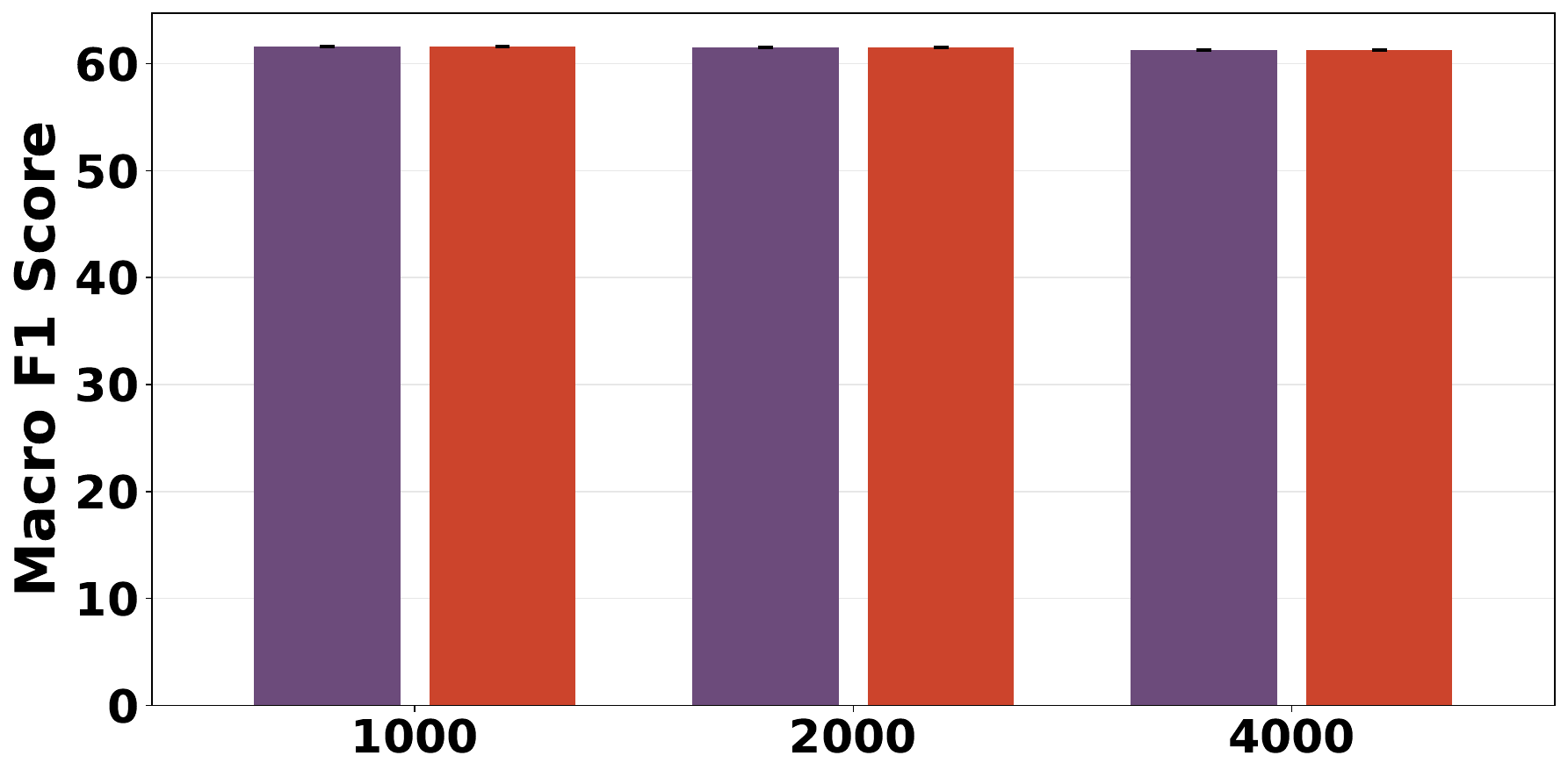} 
        \caption{Airlines}
    \end{subfigure}
    \hfill
    \begin{subfigure}{0.19\textwidth}
        \centering
        \includegraphics[width=\linewidth]{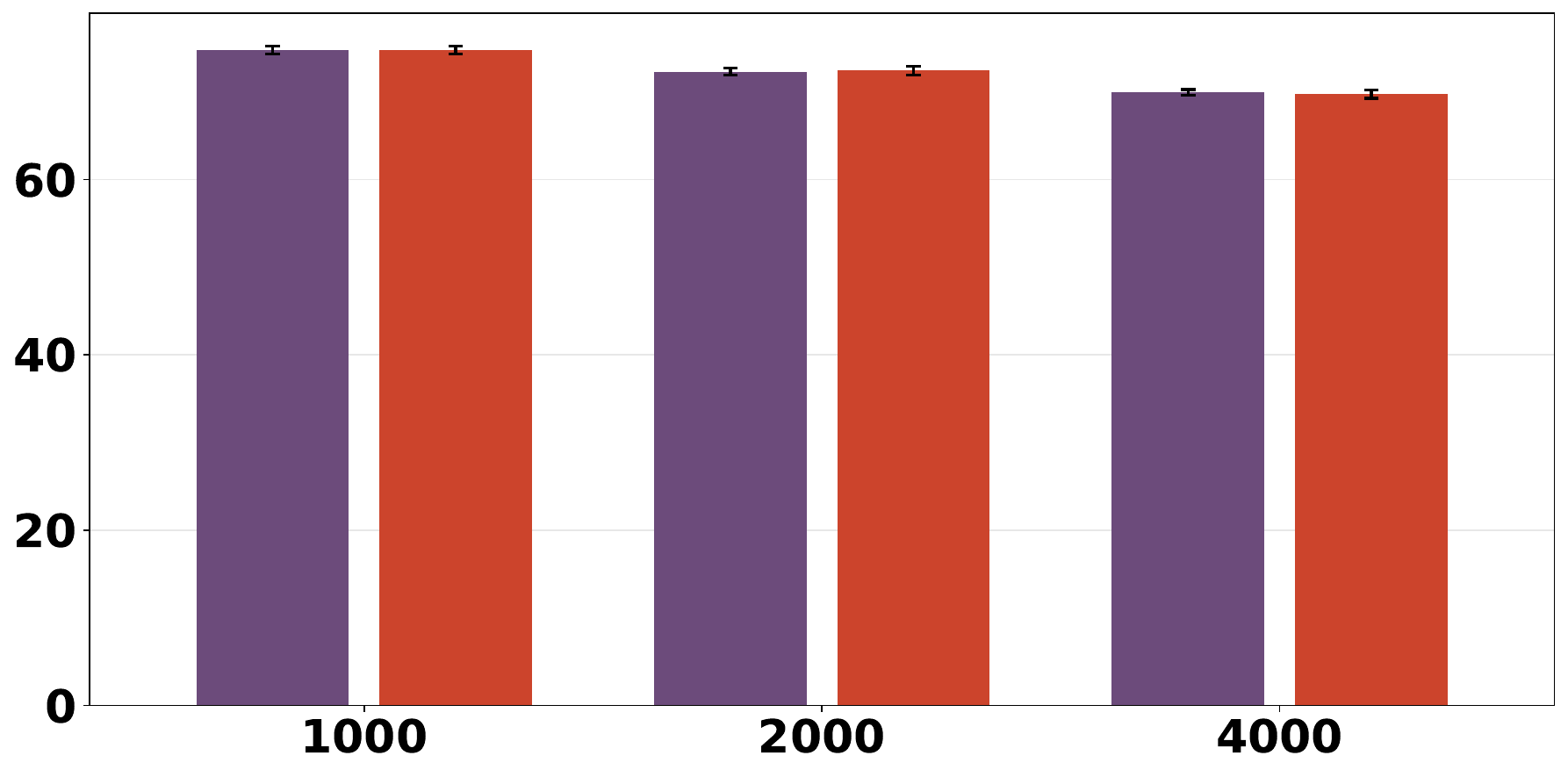} 
        \caption{Forest CoverType}
    \end{subfigure}
    \hfill
    \begin{subfigure}{0.22\textwidth}
        \centering
        \includegraphics[width=\linewidth]{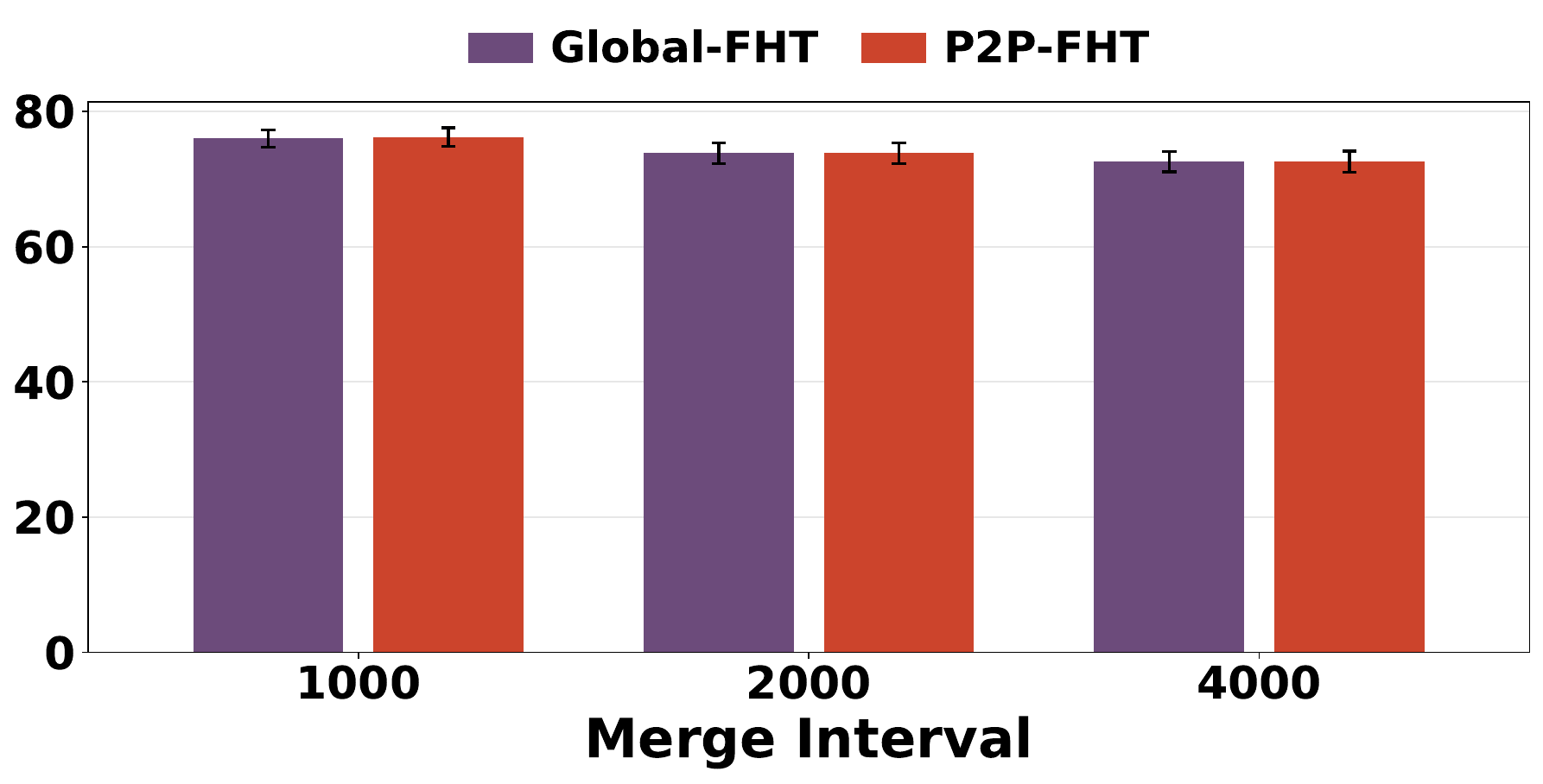} 
        \caption{Gas Sensor Array}
    \end{subfigure}
    \hfill
    \begin{subfigure}{0.19\textwidth}
        \centering
        \includegraphics[width=\linewidth]{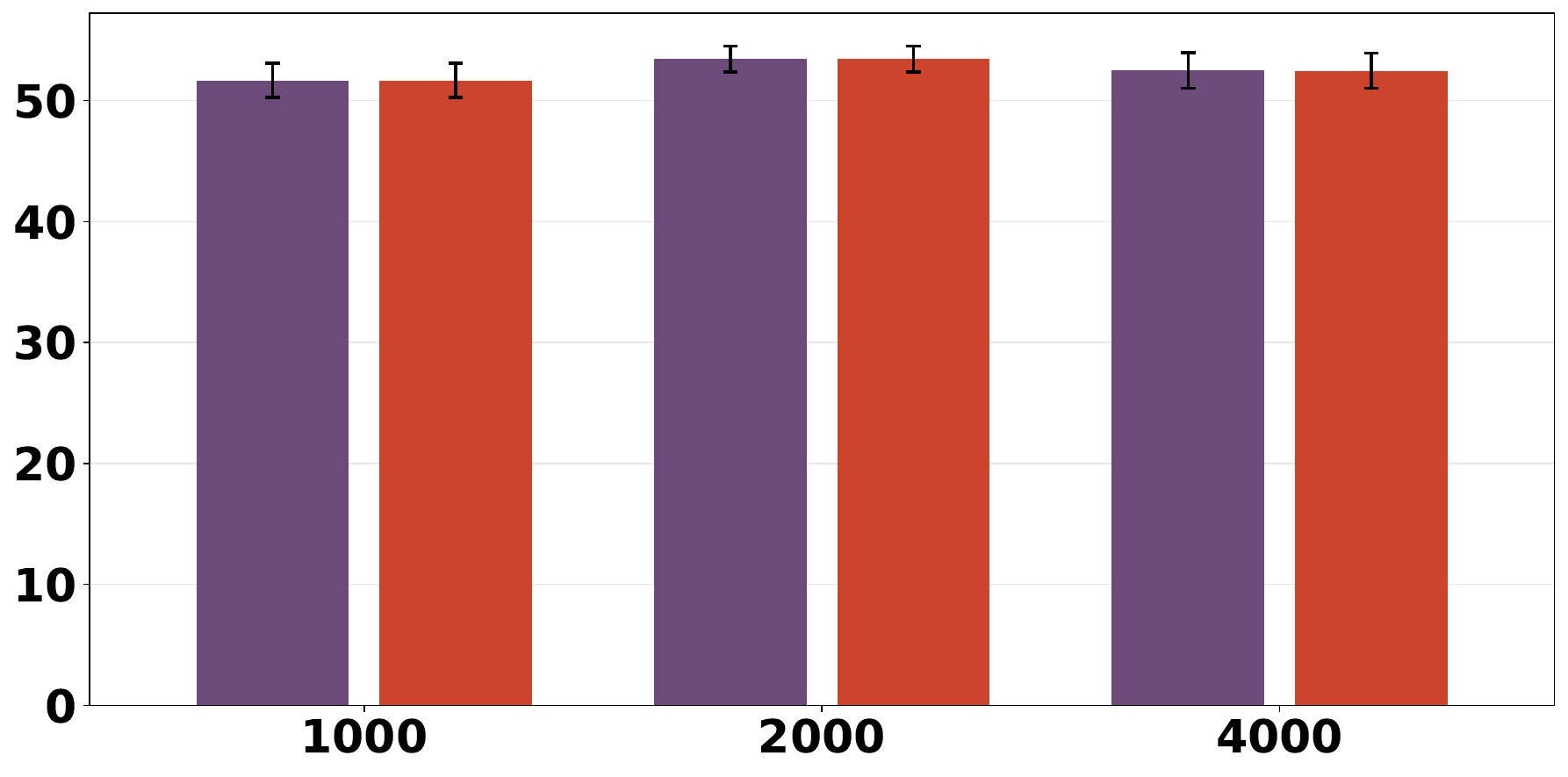} 
        \caption{Intrusion Detection}
    \end{subfigure}
    \hfill
    \begin{subfigure}{0.19\textwidth}
        \centering
        \includegraphics[width=\linewidth]{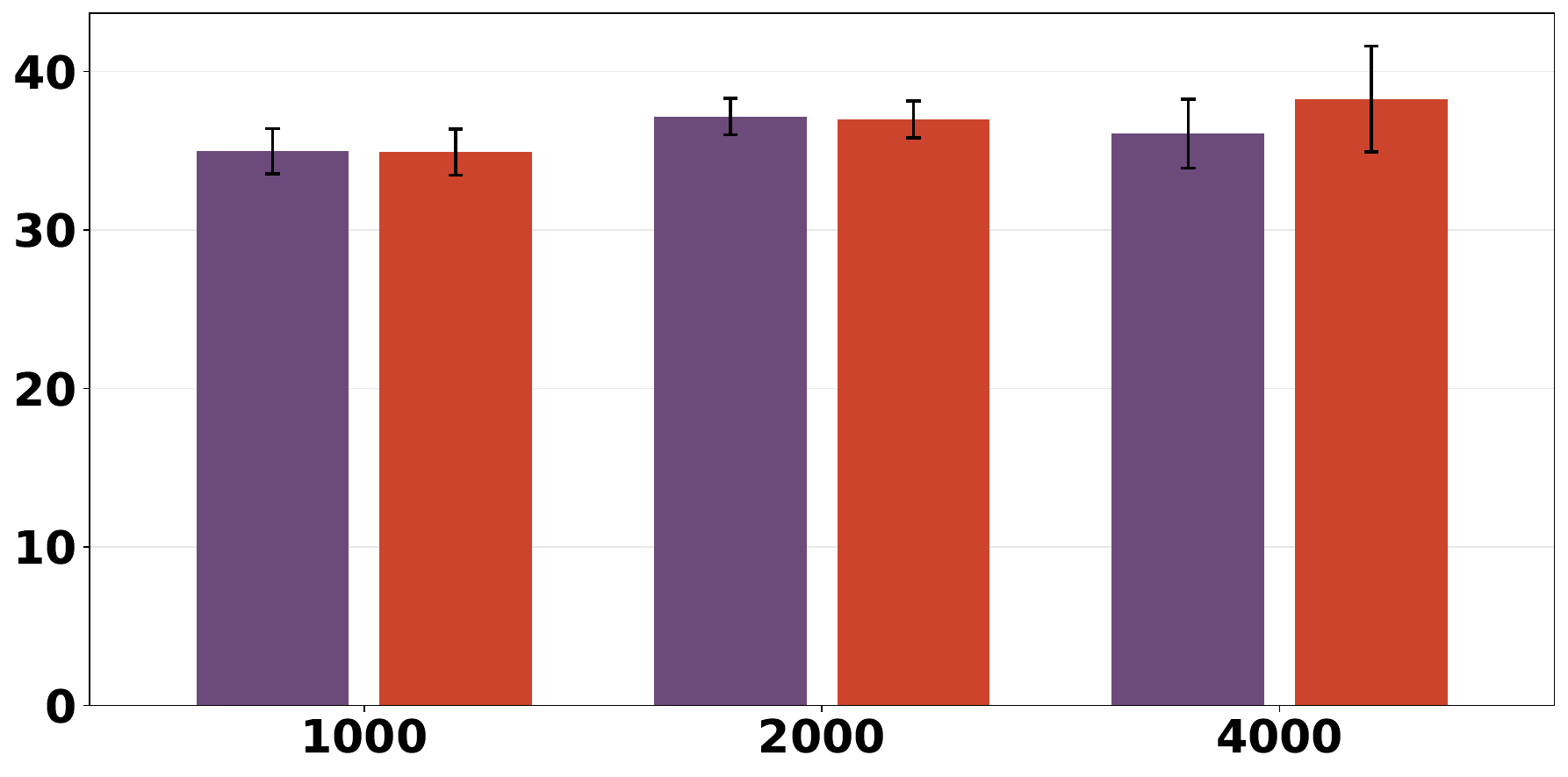} 
        \caption{Poker Hand}
    \end{subfigure}
    \vspace{-3pt}
    \caption{Impact of merge interval ($I$) on Macro F1 score ($M=10$, IID, mean and standard deviation over six seeds)}
    \Description{Impact of merge interval ($I$) on Macro F1 score ($M=10$, IID, mean and standard deviation over six seeds)}
    \label{fig:mergeInterval}
    \vspace{-3pt}
\end{figure*}

\vspace{2pt}\noindent
\textbf{Comparison with Streaming Federated Baselines.}
Fig. \ref{fig:5datasets} further shows two streaming federated baselines. 
\textit{Voting-HT} follows the communication schedule of Global-FHT but combines the exchanged trees via soft voting rather than merging them. FHT \mbox{obtains} the higher Macro F1 in all 15 configurations, by 1.0-15.0\% at $M=5$ and up to 19\% at $M=10$. Since Voting-HT exchanges the same models at the same times, the Macro F1 gap is due to the merge process.
\textit{Fed-VFDT} \cite{11272544} coordinates the split decisions of the clients without combining their leaf statistics; FHT exceeds it in all 15 configurations, by 23.1\% on average and up 28\% Macro F1.

\vspace{2pt}\noindent
\textbf{Comparison with Batch-based Federated Tree Baselines.}
Fig. \ref{fig:5datasets} also reports two non-streaming federated tree methods: \textit{Federated Random Forest} (FRF) \cite{lim2024collaborative, frf_github_repo} and \textit{FedTree} \cite{li2023fedtree}.
As batch methods train once on static data, they cannot update their models as the stream arrives continuously.
Across all five benchmarks and $M \in \{5,10,20\}$, FHT exceeds FedTree on Macro F1 by 6-38\% and FRF by 0.4-54\%. The largest margins appear for Forest CoverType, with FHT leading FedTree by 37.86\% at $M=5$ and FRF by 53.81\% at $M=20$.
These results confirm that FHT's single-pass streaming model with periodic merge provides a substantial advantage over batch-based federated tree approaches on data streams.

\subsection{Impact of Merge Interval}
\label{subsec:mergeImpact}
The merge interval $I$ represents the number of instances processed between synchronization events and governs the trade-off between communication overhead and model maturity. Frequent merging (low $I$) shares knowledge between the nodes sooner but increases overhead, whereas delayed merging (high $I$) reduces overhead but may allow local models to diverge.

We evaluate three intervals, $I \in \{1000, 2000, 4000\}$, at $M=10$ under IID partitioning (Fig. \ref{fig:mergeInterval}). The results show that the effect of $I$ depends on the dataset. Forest CoverType dropped from 74.77\% ($I=1000$) to 69.95\% ($I=4000$) and Gas Sensor from 76.01\% to 72.58\%, while Airlines showed a marginal decline (0.33\%). Intrusion Detection and Poker Hand, on the other hand, scored about 2\% higher at $I=2000$ than at $I=1000$.
Across all intervals, P2P-FHT matched Global-FHT within 0.3\%, except on Poker Hand at $I=4000$, where it scored 2.2\% higher.
Hence, decentralized structural merging achieves the same Macro F1 as global aggregation without a single point of failure, regardless of communication frequency.

\subsection{Impact of Data Heterogeneity (Non-IID)}
\label{subsec:dirichlet}

\begin{figure}[ht]
    \centering
        \begin{subfigure}{0.47\textwidth}
        \centering
        \includegraphics[width=\linewidth]{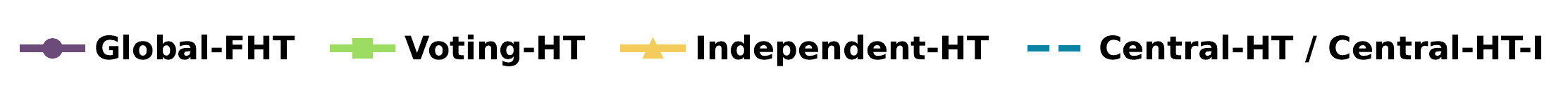}
    \end{subfigure}
    \hfill
    \begin{subfigure}{0.23\textwidth}
        \centering
        \includegraphics[width=\linewidth]{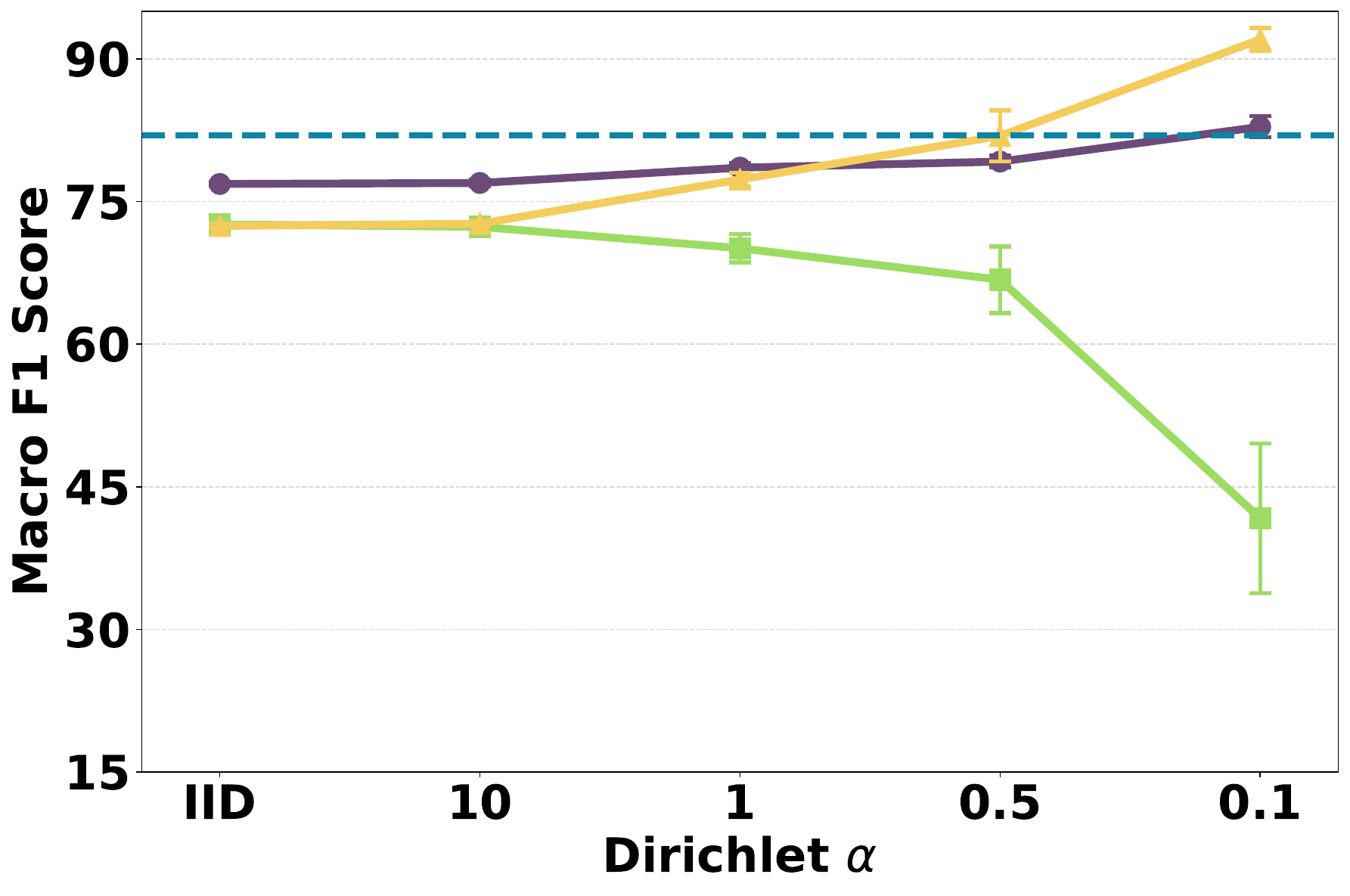} 
        \caption{Per-node evaluation}
    \end{subfigure}
    \hfill
    \begin{subfigure}{0.23\textwidth}
        \centering
        \includegraphics[width=\linewidth]{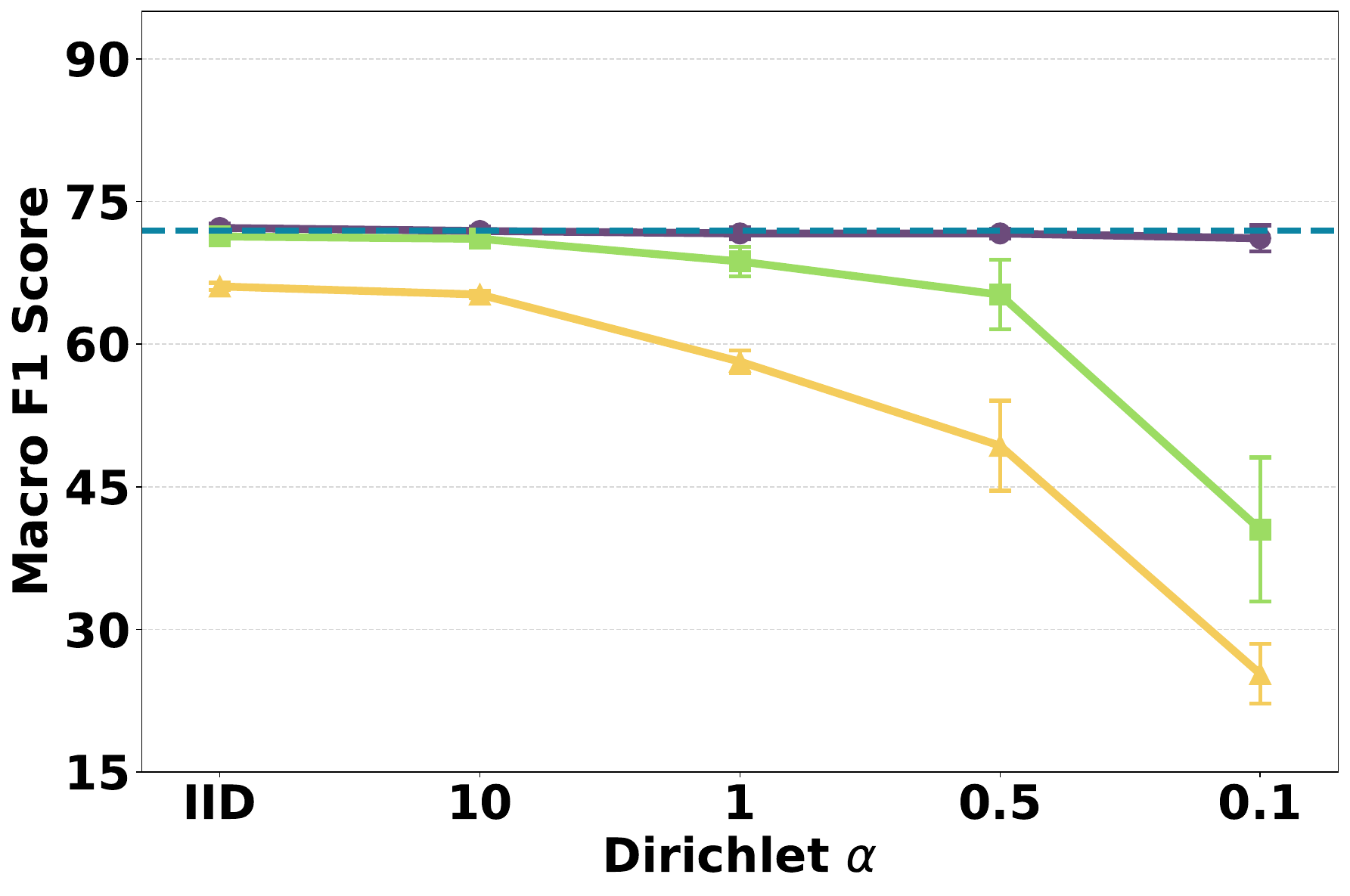} 
        \caption{Global evaluation}
    \end{subfigure}
    \caption{Impact of label skew ($\alpha$) on Macro F1 for Forest CoverType at $M=5$ under both evaluation protocols (mean over six seeds; error bars show the standard deviation). The dashed line is Central-HT in (a) and Central-HT-I in (b).}
    \Description{Impact of label skew ($\alpha$) on Macro F1 for Forest CoverType at $M=5$ under both evaluation protocols (mean over six seeds; error bars show the standard deviation). The dashed line is Central-HT in (a) and Central-HT-I in (b).}
    \label{fig:dirichletGasAndForest}
\end{figure}

Standard FL often suffers under non-IID data \cite{https://doi.org/10.48550/arxiv.1806.00582}.
We evaluated our approach across 4 Dirichlet partitioning levels, $\alpha \in \{0.1,0.5,1.0,\allowbreak10.0\}$, ranging from extreme skew ($\alpha$=0.1) to near-IID ($\alpha$=10)~\cite{hsu2019measuring}.
We report both per-node and global evaluation protocols at $M=5$. Fig. \ref{fig:dirichletGasAndForest} shows Forest CoverType as a representative example.

\vspace{2pt}\noindent
\textbf{Per-node Prequential Evaluation.}
Under per-node evaluation (Fig. \ref{fig:dirichletGasAndForest}a), the Macro F1 of FHT increases with heterogeneity, especially for multi-class or imbalanced datasets.
For example, extreme skew ($\alpha=0.1$) yields higher scores than IID partitioning for Forest CoverType (82.85\% vs. 76.84\%), Gas Sensor (88.49\% vs. 79.80\%), Intrusion Detection (62.09\% vs. 56.45\%), and Poker Hand (53.47\% vs. 40.45\%), while the Airlines dataset remains stable (61.7\%-62.0\%) across all levels of $\alpha$.
Non-IID partitioning concentrates the instances of a class on a few nodes. A class that has few instances at every node under uniform partitioning, and is often ignored by the Hoeffding bound, becomes locally frequent, so the local trees capture its boundaries and specialize in the classes of their node. Since each node is scored on its own stream, this specialization raises the per-node scores. Independent-HT, whose trees are never merged, scores even higher under this protocol at $\alpha=0.1$ (e.g., 92.0\% on Forest CoverType), which indicates that the gain is due to local adaptation.

\vspace{2pt}\noindent
\textbf{Global Prequential Evaluation.}
Under global prequential evaluation (Fig. \ref{fig:dirichletGasAndForest}b; $M=5$, $I=1000$, mean over six seeds), the Macro F1 of FHT is stable across all levels of $\alpha$; 71.1-72.2\% on Forest CoverType, 61.6-61.7\% on Airlines, 37.1-38.2\% on Intrusion Detection, 34.9-36.2\% on Poker Hand, and 52.9-60.3\% on Gas Sensor Array, the smallest stream. FHT closely matches Central-HT-I on Forest CoverType (71.9\%), Airlines (61.8\%), and Intrusion Detection (36.7\%). On Gas Sensor Array, where Central-HT-I reaches 55.5\%, FHT is 1.5-4.8\% higher under IID and for $\alpha \geq 0.5$, and 2.6\% lower at $\alpha=0.1$. On Poker Hand, FHT stays below Central-HT-I (43.2\%) at every level of $\alpha$. The increase of Macro F1 with skew observed under per-node evaluation (e.g., Forest CoverType: 76.8\% under IID vs. 82.9\% at $\alpha=0.1$) therefore reflects the adaptation of the models to their local streams, whereas the shared model performs equally well at every level of skew. The value of the merge is clearly visible against the baselines without merging. FHT is above Independent-HT on all datasets and all seeds at every $\alpha$, on average by 4.7\% under IID and 28.8\% at $\alpha=0.1$. Voting-HT is close to FHT under IID (0.8\% below on average) but degrades under skew, e.g., from 71.3\% to 40.5\% on Forest CoverType. At $\alpha=0.1$, FHT is 18.5\% higher than Voting-HT across all datasets and seeds on average.

\subsection{Computational Efficiency and Scalability}
\label{subsec:overhead}

We evaluate overhead in terms of both the \textit{average merge time per round} (computation) and the \textit{bytes transmitted per merge round} (communication). The number of merges scales with the node count $M$: the Global-FHT requires $M-1$ merges, while the P2P-FHT requires $2(M-1)$ due to its bidirectional traversal. All values are means over six seeds.
Computational costs scale approximately \textit{linearly} with $M$. In Airlines ($I=1000$), Global merge time increases from 2.2s ($M=5$) to 12.4s ($M=20$); Forest CoverType shows a similar rise (1.5s to 6.7s), while the remaining datasets stay below 2.1s. The merge interval $I$ has little effect on the merge time per round: at $M=10$, it changes by less than 10\% between $I=1000$ and $I=4000$ on four datasets, and by 0.04s on Gas Sensor. As the number of rounds halves when $I$ doubles, the total merge time decreases proportionally. Across all configurations ($M \in \{5, 10, 20\}$), P2P-FHT merge time is approximately double that of Global-FHT.

Communication costs also scale linearly with $M$, but are similar for the two topologies.
We measured bytes transmitted per round on Intrusion Detection (494k instances, 41 features, 23 classes). 
The serialized model grows with the stream to a final size of 2.3-2.5\,MB regardless of $M$ or topology, and a transfer carries 1.7-1.8\,MB on average. In Global-FHT, every node uploads its model and receives the merged model, i.e., $2M$ transfers per round, amounting to $\sim$17.4\,MB ($M=5$) and $\sim$73.5\,MB ($M=20$). In P2P-FHT, the bidirectional traversal requires $2(M-1)$ transfers, which amount to $\sim$13.9\,MB ($M=5$) and $\sim$70.0\,MB ($M=20$), slightly less than Global-FHT. The merge interval $I$ has a negligible effect on per-round cost but inversely scales the number of rounds, so a larger $I$ reduces total bandwidth proportionally.
This linear growth in both compute and bandwidth indicates that, at large scales, client sampling~\cite{pmlr-v54-mcmahan17a} would be necessary, reducing per-round cost from $O(M)$ to $O(K)$ with $K<M$ active clients~\cite{li2020federated, pmlr-v119-karimireddy20a}. Adaptive merge intervals that lengthen $I$ once performance stabilizes can further reduce costs.

\section{Discussion} 
\label{sec:discussion}

The experimental results across 5 diverse benchmarks yield several critical insights into the dynamics of federated streaming learning.
Deployment and privacy considerations are discussed in App. \ref{sec:privacy}.

\vspace{2pt}\noindent
\textbf{Mitigating Data Fragmentation.}
A consistent trend across all datasets is the performance decay of the Independent-HT baseline as the node count $M$ increases. This confirms that isolated training on data fragments prevents local models from achieving sufficient statistical confidence, resulting in suboptimal decision boundaries. In contrast, both Global-FHT and P2P-FHT successfully mitigate this fragmentation penalty. Through periodic structural merging, federated nodes recover lost performance, consistently approaching, and occasionally matching, the theoretical centralized upper bound.

\vspace{2pt}\noindent
\textbf{Resilience to Class Imbalance.}
The advantages of federation are pronounced in datasets with extreme class imbalance, such as the Intrusion Detection and Poker Hand datasets. While independent nodes maintain high accuracy by overfitting to the majority classes, their Macro F1 scores collapse (e.g., 42.07\% on Intrusion Detection at $M=20$). This suggests that rare signals are effectively lost when partitioned across isolated nodes. Our federated merge acts as a signal amplifier, aggregating sparse instances of rare labels from multiple peers to construct a global model capable of detecting minority classes that remain invisible to individual nodes.

\vspace{2pt}\noindent
\textbf{Robustness to Label Skew.} 
While standard FL typically struggles with statistical heterogeneity, FHT is robust to label skew. Under global prequential evaluation, the Macro F1 of the shared tree stays at the same level from IID to extreme skew, whereas Voting-HT and Independent-HT degrade sharply. The higher scores under per-node evaluation are due to local trees specializing in the classes of their nodes between two merges; they measure local adaptation rather than a gain from the merge. Our algorithm aggregates the leaf statistics of the local trees into a unified global tree and decides its splits on the combined statistics; the split structure of a contributor that has grown deeper is not retained, only its statistics.

\vspace{2pt}\noindent
\textbf{Synchronization Trade-offs.}
Our analysis of the merge interval $I$ indicates that frequent synchronization ($I=1000$) is optimal for predictive performance on three of the five datasets. Increasing $I$ led to a decline in Macro F1 scores on Forest CoverType, Gas Sensor, and Airlines, whereas Intrusion Detection and Poker Hand scored about 2\% higher at $I=2000$. Doubling the interval halves the number of merge rounds and, with it, the communication cost.

\vspace{2pt}\noindent
\textbf{Topological Implications: Star vs. Ring.} 
Our experiments reveal that network topology affects computational overhead but has negligible impact on Macro F1. Global-FHT and P2P-FHT achieved nearly identical performance across all metrics and datasets. However, P2P-FHT merging requires roughly $2\times$ the computational time of Global-FHT due to its bidirectional schedule. Per-round communication cost is similar across both topologies, as the ring requires $2(M-1)$ model transfers versus $2M$ for the star.
This establishes an architectural trade-off: Global topology offers superior computational efficiency, whereas P2P provides a robust, decentralized alternative that eliminates the need for a centralized coordinator.

\section{Conclusion}
\label{sec:conclusions}

In this work, we introduced the \textit{Federated Hoeffding Tree} (FHT), a framework for structural model aggregation in distributed stream mining that keeps raw data local. 
Through extensive evaluation across five diverse benchmarks, covering high dimensionality and extreme class imbalance, we demonstrated that our federated approach consistently recovers performance lost to data fragmentation. Notably, both \textit{Global-FHT} and \textit{P2P-FHT} topologies approach the centralized upper bound, with the P2P variant offering a robust alternative that eliminates single points of failure without sacrificing predictive accuracy.
Our global prequential evaluation results also show that the FHT framework is resilient to statistical heterogeneity, as the shared tree performs equally well across IID and extreme label skew, whereas voting and independent models degrade.
This work establishes structural merging as a powerful, scalable paradigm for collaborative knowledge discovery in decentralized streaming environments. 
Extending the FHT to drift-adaptive trees, such as the Hoeffding Adaptive Tree, whose per-node change detectors and alternate subtrees must also be combined across clients, is left as future work.

\begin{acks}
This work was supported by the HYPER-AI project, funded by the European Union under Horizon Europe Grant Agreement No. 101135982.
\end{acks}


\bibliographystyle{ACM-Reference-Format}
\bibliography{sample-base}

\clearpage
\balance

\section{Appendices}

\subsection{Theoretical Analysis}
\label{sec:theory}

This section shows that, for stationary streams (streams whose distribution does not change over time) under IID partitioning, the merged FHT converges to a centralized HT trained on the global stream via framing the recursive merge (Algorithm \ref{alg:node_merge}) as a statistically bounded approximation that converges to exact centralized aggregation. 

\begin{proposition}[Asymptotic Convergence under IID Streams]
\label{prop:iid_convergence}
Let $\mathcal{S}$ be a stationary data stream partitioned IID across $M$ nodes with finite merge interval $I$, and let $T_{\mathrm{FHT}}^{(t)}$ denote the global Federated Hoeffding Tree after processing $t$ global instances with confidence parameter $\delta \in (0, 1)$. Assuming bounded numeric attributes and a deterministic tie-breaking rule on information gain, as $t \to \infty$:
\begin{enumerate}
    \item The split-routing estimation error in Case~3 vanishes at rate $\mathcal{O}\!\left(\sqrt{\ln(1/\delta)/2 \cdot TotalObserved(c)}\right)$ for each observed class $c$ with $TotalObserved(c)$ post-split observations.
    \item $T_{\mathrm{FHT}}^{(t)}$ converges in tree structure and leaf sufficient statistics to the centralized Hoeffding Tree $T_{\mathrm{Central}}^{(t)}$ trained on $\mathcal{S}$, inheriting its asymptotic consistency guarantee \cite{10.1145/347090.347107} with probability at least $1 - \delta$.
\end{enumerate}
\end{proposition}

\noindent\textbf{Justification (Case-by-Case Analysis).} We establish Proposition~\ref{prop:iid_convergence} by analyzing each merge case in Algorithm \ref{alg:node_merge}:

\vspace{2pt}
\noindent
\textbf{Case 1 (leaf+leaf)}: performs an exact aggregation of sufficient statistics; numeric observers are combined via Chan et al.'s parallel formulas (Eq. 1-3) \cite{10.1007/978-3-642-51461-6_3}, which are mathematically equivalent to centralized aggregation.

\vspace{2pt}
\noindent
\textbf{Case 2a (split+split; same split test)}: the merge process follows the existing tree structure recursively until one of the other cases is reached.

\vspace{2pt}
\noindent
\textbf{Case 2b (split+split; different split tests)}: the accumulator's split subtree is folded into a single leaf that sums the total and block statistics of the subtree. The observers stored at a split node hold the statistics gathered before the split, and the leaf observers hold those gathered after it, so the sum rebuilds the region's statistics without counting anything twice. The contributor's split node is then merged into this leaf using Case 4. The split structure of the region is discarded and decided again on the combined statistics.

\vspace{2pt}
\noindent
\textbf{Case 4 (leaf+split)}: aggregates the contributor's leaves into a single temporary leaf, preserving all statistical evidence, and then recursively merges it into the accumulator leaf using Case 1. 
Since Cases 1, 2b, and 4 reduce to an exact summation of sufficient statistics, they introduce no approximation error, and the merged tree inherits the same asymptotic properties as the centralized HT.

\vspace{2pt}
\noindent\textbf{Case 3 (split+leaf) (Alg. 2)}: the proportion $p_k(c)=W_{child_k}(c)/\allowbreak TotalObserved(c)$ estimates the true probability that an instance of class $c$ would route to child $k$ under the accumulator's split. Here, $W_{child_k}(c)$ is the number of class $c$ instances observed at child $k$, and $TotalObserved(c)$ is the total number of class $c$ instances observed across all children of the split node. This proportion $p_k(c)$ is the Maximum Likelihood Estimate (MLE) of the true routing probability $P_{true}(child_k|class=c)$.
The error between the estimate $p_k(c)$ and the true probability $P_{true}(child_k|class=c)$ can be formally bounded using the Hoeffding inequality, the same statistical tool that underlies the Hoeffding Tree's split decisions \cite{10.1145/347090.347107}. The bound states that with probability at least $1-\delta$:

\begin{equation}
\left| {p}_k(c) - P_{true}(child_k|class=c) \right|\le \sqrt{\frac{R^2 \cdot \ln(1/\delta)}{2 \cdot TotalObserved(c)}}
\end{equation}

Here, $R$ is the range of the estimated quantity and $\delta$ is the confidence parameter (the allowed probability that the bound is violated, the same parameter used by the Hoeffding Tree for split decisions; set to 0.1 in our experiments). Since ${p}_k(c)$ is a proportion, its value is always between 0 and 1; hence, $R=1$.
This bound has two important properties. First, it decreases as $TotalObserved(c)$ grows; the more instances of class $c$ the accumulator has observed across its children, the more accurate the routing estimate becomes. Second, by the law of large numbers, which states that sample averages converge to their true expected values as the number of observations increases, the estimate ${p}_k(c)$ converges to the true probability $P_{true}(child_k|class=c)$ as $TotalObserved(c) \to \infty$, making the allocation asymptotically exact. 
When class $c$ has not been observed below the split, $TotalObserved(c)=0$ and the estimate is undefined; Algorithm 2 then uses the child's share of all instances, or $1/K$ if nothing has been observed below the split. The bound therefore applies only to the classes observed below the split.

\vspace{2pt}
\noindent\textbf{Convergence to the centralized HT.} Under IID partitioning, all nodes observe data from the same distribution, so the true routing $P_{true}(child_k|class=c)$ is the same for both the accumulator and contributor. This means the accumulator's estimate, computed from its own data, is also valid for distributing the contributor's data. 
As more data arrives, the Hoeffding bound drives all local trees toward the same split decisions, so their structures increasingly align and structural mismatches (Cases 2b, 3, and 4) become less frequent.
As the trees converge structurally, merging becomes predominantly exact (Cases 1 and 2a). Furthermore, even when Case 3 occurs, its approximation error diminishes as $TotalObserved(c)$ grows. 
In non-IID settings, we make no convergence claim; the behavior of FHT under label skew is evaluated empirically in Section \ref{subsec:dirichlet}, which demonstrates that FHT's performance closely matches that of Central-HT-I for three of the five datasets.
Overall, our merge procedure is grounded in the same statistical foundation as the HT itself \cite{10.1145/347090.347107}, 
providing, under IID partitioning, a principled asymptotic convergence toward the centralized HT model, establishing Proposition~\ref{prop:iid_convergence}.

\subsection{Empirical Analysis}
\label{sec:empirical}

The structural alignment predicted by our theoretical analysis holds empirically across all five benchmarks (Table~\ref{tab:mismatch-freq}). Over 95\% of all merge operations are exact structural matches (Cases~1 and~2a), while structural mismatches (Cases~2b, 3, and~4) account for only $0.01\%$ to $4.63\%$ of total pairings. The highest rate occurs on Gas Sensor Array (non-IID) solely due to its smaller total node count ($\approx 2{,}100$ pairings). Across every dataset and partitioning scheme, mismatches are dominated by Case~3 (occurring at least $10\times$ more frequently than Case~4), whereas conflicting split tests (Case~2b) are negligible, firing at most $28.5$ times per run on average ($< 0.0003\%$ of pairings on the four larger streams). Notably, extreme label skew ($\alpha=0.1$) does not appreciably inflate the mismatch rate relative to IID, confirming that periodic broadcast synchronization keeps local tree topologies tightly aligned.

\begin{table}[ht]
\centering
\small
\caption{Per-case merge counts at $M{=}10$, $I{=}1000$, Global-FHT, mean over 6 seeds; non-IID is $\alpha{=}0.1$. Mismatch \% = (Case 2b + Case 3 + Case 4) / total.}
\label{tab:mismatch-freq}
\setlength{\tabcolsep}{4.5pt}
\begin{tabular}{l|l|rrrrr|r}
\hline
Dataset & Part. & C1 & C2a & C2b & C3 & C4 & Mism.\% \\
\hline
Airlines & IID & 88.8M & 4.41M & 2.7 & 9,686 & 738 & 0.011\% \\
 & non-IID & 88.1M & 4.42M & 2.7 & 8,719 & 832 & 0.010\% \\
\hline
Forest & IID & 2.56M & 2.55M & 13.2 & 4,668 & 24 & 0.092\% \\
CoverType & non-IID & 2.54M & 2.54M & 14.2 & 4,189 & 110 & 0.085\% \\
\hline
Gas Sensor & IID & 1,255 & 1,050 & 0.2 & 94 & 0 & 3.926\% \\
Array & non-IID & 1,045 & 923 & 3.5 & 88 & 4 & 4.628\% \\
\hline
Intrusion & IID & 483K & 98,695 & 0.0 & 150 & 0 & 0.026\% \\
Detection & non-IID & 452K & 94,578 & 1.5 & 140 & 10 & 0.028\% \\
\hline
Poker & IID & 5.33M & 4.56M & 5.2 & 4,794 & 45 & 0.049\% \\
Hand & non-IID & 5.46M & 4.62M & 28.5 & 5,113 & 258 & 0.054\% \\
\hline
\end{tabular}
\end{table}

To isolate the impact of Case~3 routing, we compare our class-conditional proportional redistribution (Proportional) against dividing contributor statistics equally across accumulator branches (Uniform) and discarding the contributor's leaf statistics (No~C3) on Gas Sensor Array, the benchmark with the highest structural mismatch rate, under severe label skew ($\alpha = 0.1$, $I=1000$). Because Case~3 governs how unsplit statistics are integrated into the shared tree, we evaluate global generalization via global prequential evaluation across six seeds (Table~\ref{tab:case3-ablation}).

\begin{table}[h]
\centering
\small
\caption{Case 3 ablation on Gas Sensor, non-IID $\alpha{=}0.1$, $I{=}1000$, global prequential evaluation, mean over six seeds: proportional redistribution (Proportional), uniform allocation (Uniform), and no redistribution (No C3).}
\label{tab:case3-ablation}
\setlength{\tabcolsep}{3pt}
\begin{tabular}{l|ccc|ccc}
\hline
Config & \multicolumn{3}{c|}{Accuracy (\%)} & \multicolumn{3}{c}{Macro F1 (\%)} \\
 & Proportional & Uniform & No C3 & Proportional & Uniform & No C3 \\
\hline
M=5  & \textbf{54.54} & 53.22 & 52.84 & \textbf{52.89} & 51.69 & 51.51 \\
M=10 & \textbf{58.01} & 57.52 & 52.26 & \textbf{57.02} & 55.88 & 51.27 \\
M=20 & 60.22 & \textbf{60.56} & 53.73 & 57.97 & \textbf{58.22} & 52.14 \\
\hline
\end{tabular}
\end{table}

Proportional redistribution achieves the strongest global model at $M=5$ and $M=10$ (outperforming Uniform by $+1.20\%$ and $+1.14\%$ Macro~F1, respectively) and remains almost indistinguishable from Uniform at $M=20$ (within $0.34\%$ Accuracy and $0.25\%$ Macro~F1), where smaller per-node batch sizes ($I/M = 50$) yield noisier class-routing estimates. Discarding the contributor's statistics (No~C3) degrades performance across every setting, reducing Accuracy by $1.70\%$--$6.49\%$ and Macro~F1 by $1.38\%$--$5.83\%$ relative to Proportional. Note that Cases 1, 2, and 4 cannot be similarly ablated without leaving the recursive merge undefined for fundamental node-pair configurations.

\subsection{Deployment and Privacy Considerations}
\label{sec:privacy}

A merge round consists of $M-1$ sequential merges in Global-FHT and $2(M-1)$ in P2P-FHT, and about two transfers of a serialized tree per node (Section \ref{subsec:overhead}). This cost is acceptable where several organizations each observe a stream they cannot share and need a common model that is refreshed every few minutes rather than per instance, such as hospitals combining patient-monitoring streams, industrial plants combining sensor streams for fault detection, and organizations combining network traffic logs for intrusion detection. Two of our benchmarks come from such settings (Gas Sensor Array and Intrusion Detection).

FHT keeps raw data local and shares only tree structures and statistics, but these statistics can still leak information. We consider \textit{honest-but-curious} participants, who follow the protocol but try to recover individual training instances from the statistics they receive. The shared class counts and per-class means, variances, and minimum and maximum values expose an instance when a client holds a single instance of a class in a round, and the extrema are exact values of real instances. In our measurements on a single-leaf tree ($M=10$, $I=1000$), which give a lower bound because a grown tree divides the data into smaller groups, up to 0.56\% of the instances could be reconstructed exactly, with all their attribute values, mostly in imbalanced multi-class streams, while a single attribute value was revealed for up to 12\% of the instances on Gas Sensor Array, the smallest and highest-dimensional stream. Like all tree-based FL, FHT also remains susceptible to model inversion or membership inference attacks \cite{Hu2025MIA}. Larger merge intervals reduce these leaks; exact extrema can be replaced by public attribute ranges, and statistics of groups with few instances can be withheld. Limiting confidence precision \cite{Fredrikson2015ModInv}, secure aggregation, or Differential Privacy via calibrated noise can be integrated for stronger guarantees. These mitigations involve a performance-privacy trade-off, making their adoption depend on the application's specific security requirements.

\end{document}